\documentclass[letterpaper]{article} % DO NOT CHANGE THIS
\usepackage{aaai2027}  % DO NOT CHANGE THIS
\usepackage[hyphens]{url}  % DO NOT CHANGE THIS
\usepackage{graphicx} % DO NOT CHANGE THIS
\usepackage{natbib}  % DO NOT CHANGE THIS AND DO NOT ADD ANY OPTIONS TO IT
\usepackage{caption} % DO NOT CHANGE THIS AND DO NOT ADD ANY OPTIONS TO IT
\usepackage{algorithm}
\usepackage{algorithmic}
\usepackage{amsmath}
\usepackage{amssymb}
\usepackage{booktabs}
\usepackage{multirow} % 提供 \multirow
\usepackage{adjustbox}

\usepackage[utf8]{inputenc} % allow utf-8 input
\usepackage[T1]{fontenc}    % use 8-bit T1 fonts
\usepackage{amsfonts}       % blackboard math symbols
\usepackage{nicefrac}       % compact symbols for 1/2, etc.
\usepackage{microtype}      % microtypography
\usepackage[most]{tcolorbox}
\usepackage{framed}
\usepackage{mdframed}
\usepackage[table]{xcolor}

\usepackage{circledsteps}
\pgfkeys{/csteps/inner color=white}
\pgfkeys{/csteps/fill color=black}
\pgfkeys{/csteps/outer color=black}
\usepackage{mathtools}
\usepackage{amsthm}
\usepackage{tablefootnote}
\usepackage[flushleft]{threeparttable}
\usepackage{capt-of}

\usepackage{makecell}

\theoremstyle{plain}

\theoremstyle{definition}

\theoremstyle{remark}

\usepackage{newfloat}
\usepackage{listings}
\DeclareCaptionStyle{ruled}{labelfont=normalfont,labelsep=colon,strut=off} % DO NOT CHANGE THIS
\floatstyle{ruled}
\newfloat{listing}{tb}{lst}{}
\floatname{listing}{Listing}

\usepackage{booktabs}

\title{Large Language Model-Empowered Co-Evolutionary Model Merging for Neural Vehicle Routing Solvers}
\author {
    Zikang Yu\textsuperscript{\rm 1},
    Jiahai Wang\textsuperscript{\rm 1}\corresponding,
    Jinbiao Chen\textsuperscript{\rm 2}\corresponding,
    Zhanhong Fang\textsuperscript{\rm 1},
    Junyi Luo\textsuperscript{\rm 1},
    Yi Chen\textsuperscript{\rm 1}
}
\affiliations {
    \textsuperscript{\rm 1}School of Computer Science and Engineering, Sun Yat-sen University, P.R. China\\
    \textsuperscript{\rm 2}Department of Industrial Systems Engineering and Management, National University of Singapore\\
    yuzk6@mail2.sysu.edu.cn, wangjiah@mail.sysu.edu.cn, bill.cjb@nus.edu.sg, \\ fangzhh6@mail2.sysu.edu.cn, luojy79@mail2.sysu.edu.cn, cheny2596@mail2.sysu.edu.cn
}

\begin{document}

\maketitle

\begin{abstract}
Neural Combinatorial Optimization (NCO) for multi-task Vehicle Routing Problems (VRPs) often struggles to balance specialization and generalization, as multi-task learning may sacrifice specialized capabilities due to negative transfer. While model merging offers a retraining-free alternative to synthesize a unified generalist from diverse experts, existing methods rely on fixed merging rules that are ill-suited to perturbation-sensitive NCO models and single-role populations that may lose task-specific capabilities. To address this, we propose Large Language Model (LLM)-Empowered Co-Evolutionary Model Merging (CEMM), a framework that co-evolves merging algorithms and source models.
For algorithm evolution, CEMM uses LLMs to generate merging programs tailored to evolving NCO models and selects them according to their task-wise marginal contributions. For model evolution, CEMM uses task-wise NCO objectives to maintain a dual-role population, preserving specialized capabilities while continuously improving the generalist.
Experiments on five representative VRP variants across two NCO backbones demonstrate that CEMM outperforms multi-task learning, model-merging baselines, and even several task-specific experts. When combined with ensemble inference, its performance can be further enhanced.
Code is available at \url{https://github.com/yuzikang0/CEMM}.
\end{abstract}

\begin{table*}[t]
  \centering
  \setlength{\tabcolsep}{4pt}
  \small
  \resizebox{\textwidth}{!}{
  \begin{tabular}{ll|cc|cc}
    \toprule
    & Merging Methods
    & Source Models
    & Role Configuration
    & Merging Algorithms
    & Algorithm Design  \\
    \midrule

    \multirow{4}{*}{\rotatebox[origin=c]{90}{\fontsize{8}{9}\selectfont Static}}
    & Task Arithmetic~\cite{task_arithmetic} %(2023)
    & Fixed Task-Aligned Experts
    & Single-Role
    & Task Vector Arithmetic
    & Handcrafted  \\

    & Dare Ties~\cite{DARE} %(2024)
    & Fixed Task-Aligned Experts
    & Single-Role
    & Drop \& Rescale
    & Handcrafted  \\

    & PCB~\cite{PCB} % (2024)
    & Fixed Task-Aligned Experts
    & Single-Role
    & Competition Balancing
    & Handcrafted \\

    & Wudi~\cite{WUDI} % (2025)
    & Fixed Task-Aligned Experts
    & Single-Role
    & Gradient-Based Optimization
    & Handcrafted  \\

    \midrule

    \multirow{3}{*}{\rotatebox[origin=c]{90}{\fontsize{8}{9}\selectfont Dynamic}}
    & Model Swarm~\cite{Model_Swarms} % (2025)
    & Evolving Generalist Population
    & Single-Role
    & Velocity-Based Update
    & Handcrafted \\

    & Genome~\cite{genome} % (2025)
    & Evolving Generalist Population
    & Single-Role
    & Crossover \& Mutation
    & Handcrafted \\

    & \cellcolor[gray]{0.8} CEMM (Ours)
    & \cellcolor[gray]{0.8}\parbox[c]{4.36cm}{\centering Evolving Population with \\ Generalist \& Task-Aligned Experts}
    & \cellcolor[gray]{0.8} Dual-Role
    & \cellcolor[gray]{0.8}\parbox[c]{3.3cm}{\centering Evolving \\ Algorithm Population}
    & \cellcolor[gray]{0.8}\parbox[c]{1.8cm}{\centering LLM- \\ Generated} \\

    \bottomrule
  \end{tabular}
  }
    \caption{Comparison between CEMM and existing model merging methods.}
  \label{merging-paradigms}
\end{table*}

\section{Introduction}
\label{sec:introduction}
Vehicle Routing Problems (VRPs) are a central class of combinatorial optimization problems with broad real-world impact, spanning logistics~\cite{zong2022rbg}, transportation~\cite{fu2025bi}, and manufacturing~\cite{fu2025integrated}.
Traditional exact solvers and heuristic algorithms constitute the foundation of solving VRPs in operations research.
Nevertheless, the NP-hard nature of VRPs makes it challenging to simultaneously attain computational efficiency and high solution quality.
In response, neural combinatorial optimization (NCO) has emerged as a promising alternative, enabling trained neural solvers to rapidly generate high-quality solutions via learned constructive heuristics.

Despite their success on idealized problems such as the Capacitated VRP (CVRP), real-world routing applications rarely conform to a single problem setting~\cite{goh2025shield}.
Instead, practical systems must handle a diverse collection of VRP variants, such as Open VRP (OVRP) or VRP with Time Windows (VRPTW), each imposing distinct constraints and inducing qualitatively different policies. This diversity exposes a fundamental dilemma for NCO: how to balance specialization with generalization.
Existing approaches largely fall into two paradigms.
Training specialized models tailored to specific VRP variants (i.e., single-task experts) yields high performance but incurs prohibitive costs in training and deployment, offering zero cross-task flexibility. Conversely, Multi-Task Learning (MTL) strives for a unified generalist but often suffers from negative transfer, where conflicting optimization landscapes compromise overall performance. This tension raises a pivotal question: \emph{Can we synthesize a robust generalist by effectively integrating the capabilities of pre-trained experts, thereby bypassing the inherent limitations of training from scratch?}

To materialize this potential, we turn to model merging, a compelling paradigm for capability integration that has recently surfaced in the broader deep learning landscape. Fundamentally, model merging seeks to synthesize a unified model by directly combining the parameters of multiple fine-tuned models, offering a practical mechanism to fuse expert skills without the burden of joint retraining. Recent studies have demonstrated that model merging can effectively integrate diverse capabilities across domains like instruction following~\cite{huang2024chat}, model safety~\cite{farn2024safeguard}, and multimodal learning~\cite{li-etal-2025-transferring}. Inspired by these precedents, this paper introduces model merging as a powerful new paradigm for NCO, demonstrating its efficacy in synthesizing generalist neural models.

However, directly transferring existing model merging methods to NCO is non-trivial. Fundamentally, the efficacy of model merging hinges on two critical components: the \emph{merging algorithms} (how to merge) and the \emph{source models} (what to merge). As summarized in Table~\ref{merging-paradigms}, existing approaches, whether \emph{static} or \emph{dynamic}, face systemic limitations in both aspects:
(1) Handcrafted Merging Algorithms. Both static and dynamic methods rely on fixed merging algorithms (e.g., arithmetic rules or evolutionary operators). These rigid algorithms lack the adaptability to handle the complex parameter compatibility issues among NCO models, especially within the continuously evolving population of dynamic methods.
(2) Single-Role Source Models. Multi-task VRPs solving involves variants with distinct constraints, making their task-specific capabilities heterogeneous. Static methods cannot improve their fixed expert sets, whereas dynamic methods evolve a single generalist population through average-fitness selection.
This selection pressure drives the population toward homogeneity, eroding the distinct capabilities required by handling distinct VRP variants.

To address these challenges, we propose \textbf{Large Language Model-Empowered Co-Evolutionary Model Merging (CEMM)}, a framework that co-evolves merging algorithms and source models.
(1) In the algorithm space, CEMM represents merging algorithms as executable programs generated by LLMs. LLM-generated candidates are evaluated directly using task-wise NCO objectives, enabling the automatic discovery of merging algorithms tailored to evolving NCO models. Complementarity-driven selection further retains algorithms that address task-wise weaknesses of the current population.
(2) In the model space, CEMM uses task-wise NCO objective signals to maintain a dual-role population comprising a task-aligned expert pool and a global generalist.
This objective-guided role assignment preserves task-specific capabilities while continuously integrating them into the generalist.
These synergistic mechanisms create a self-reinforcing flywheel: superior merging algorithms integrate source models more effectively, yielding elite models that, in turn, serve as higher-quality raw materials for future algorithmic discovery.
Our contributions are threefold:

(1) We introduce model merging as a viable paradigm for generalizing neural vehicle routing solvers. We identify two obstacles to directly transferring existing model-merging methods to NCO: merging rules cannot adapt to evolving NCO source models (\emph{how to merge}), while fixed experts cannot improve and single-role evolving populations may lose task-specific diversity (\emph{what to merge}).
(2) To address these challenges, we propose CEMM, a co-evolutionary framework that jointly evolves merging algorithms and source models. For \emph{how to merge}, CEMM uses LLMs to generate executable merging programs and introduces a complementarity-driven selection mechanism to prioritize algorithms that complement the current population across tasks. For \emph{what to merge}, task-wise NCO objectives guide a dual-role population that decouples expert preservation from generalist optimization. This closed loop enables merging strategies to adapt to the evolving NCO models while mitigating population homogenization.
(3) Extensive experiments on five representative VRP variants across two NCO backbones demonstrate that CEMM outperforms MTL and SOTA model merging methods, while also surpassing task-specific experts in several settings. Optional ensemble inference further improves performance.

\section{Related Work}
\subsection{Neural Combinatorial Optimization for VRPs}
\noindent\textbf{Single-Task VRP Solvers.}
Most existing NCO research focuses on specialized solvers trained for a single VRP variant. Among them, POMO~\cite{pomo} has become a widely adopted backbone due to its strong performance and inference efficiency, and has inspired a large body of follow-up work~\cite{fang2025ucpo, luoboosting, yang2026learning, meng2025uniteformer, liao2025bopo, chen25, chenneural, chen2023efficient, chen23, chen2022deep}. Crucially, relying on single-task experts incurs prohibitive training and deployment costs, as a distinct model is required for every VRP variant.

\noindent\textbf{Multi-Task VRP Solvers.}
To improve generalization across VRP variants, recent studies explore unified training paradigms~\cite{cada, mvmoe, pan2025multi}.
Approaches such as POMO-MTL~\cite{pomomtl} and CoEKS~\cite{coeks} target out-of-distribution generalization, while RF-TE~\cite{routefinder}, a widely adopted baseline, employs mixed-batch training to enhance robustness across seen variants.
However, multi-task learning often suffers from negative transfer, where conflicting optimization signals lead to compromised performance relative to specialized experts.

\subsection{Model Merging Methods}

\noindent\textbf{Static Methods.} Representative approaches, including Task Arithmetic~\cite{task_arithmetic}, PCB~\cite{PCB}, Dare Ties~\cite{DARE} and Wudi~\cite{WUDI}, typically merge parameters of multiple fine-tuned models according to predefined arithmetic rules, producing a merged model in a single step. These methods rely on the implicit assumption of linear compatibility in the parameter space, which is not always guaranteed in NCO models.

\noindent\textbf{Dynamic Methods.} Conversely, dynamic methods introduce iterative optimization over model parameters, dynamically selecting models for recombination according to predefined operators.
Recently, Model Swarm~\cite{Model_Swarms} employs particle swarm optimization to explore the weight space, while the SOTA Genome~\cite{genome} utilizes an ensemble strategy within a genetic algorithm framework to better leverage population experience.
However, these approaches rely on handcrafted evolutionary operators and typically evolve a generic model population guided by average fitness. In contrast, we propose a co-evolutionary framework that synergistically evolves merging algorithms and a dual-role model population, enabling the continual integration of expertise into a strong generalist.

\subsection{LLMs for Optimization}
Recent applications of LLMs in optimization include direct solving~\cite{jiang2025LLMcosolver, yu2027FAPO}, heuristic design~\cite{liu2025eohs, novikov2025alphaevolve, zhengmonte, chu2026paevo, guo2025nested, xie2025LLM}, and automated modeling~\cite{chen2026automated, chen2026reinforcement}.
However, these approaches often overlook the rich optimization knowledge embedded in well-established NCO models, thereby limiting their performance.
In contrast, this paper adopts a novel perspective by employing LLMs to automatically generate model merging algorithms that operate directly on model parameters.
This design effectively bridges two distinct strengths: the general-purpose code generation capabilities of LLMs and the specialized domain solving capabilities of NCO models.

\section{Preliminaries}
\paragraph{Vehicle Routing Problems.}
The Capacitated Vehicle Routing Problem (CVRP) serves as the cornerstone of VRP research. Formally, an instance is defined on a graph $G=(V, E)$, where $V=\{v_0, v_1, \dots, v_N\}$ denotes the set of nodes and $E$ denotes the set of edges. The node $v_0$ serves as the depot, while the remaining nodes $V \setminus \{v_0\}$ represent customers. Each customer $v_i$ is associated with a 2D coordinate and a specific demand, serviced by a fleet of vehicles subject to a uniform capacity constraint. The objective is to construct a set of routes $\pi$ that visits all customers exactly once, satisfying capacity limits, while minimizing the total cost (Euclidean distance).
Real-world scenarios often extend CVRP with additional constraints, leading to diverse VRP variants.
This paper focuses on four widely studied extensions:
(1) \textit{Open routes (O)}: Vehicles are not required to return to the depot after their final service.
(2) \textit{Backhaul (B)}: Customers are partitioned into linehaul nodes (requiring delivery from the depot) and backhaul nodes (requiring pickup to the depot). Linehaul customers must be served before backhaul customers.
(3) \textit{Duration limit (L)}: Each route is constrained by a maximum allowable travel distance or time.
(4) \textit{Time windows (TW)}: Each customer must be serviced within a predefined time interval and all vehicles must return to the depot by a global deadline.

In a multi-task VRP setting, we consider a collection of $M$ distinct problem variants $\mathcal{T} = \{T_1, T_2, \dots, T_M\}$. While expert models trained on individual tasks often achieve strong performance for their respective variants, they lack generalization across tasks. Our goal is to synthesize these task-specialized models into a generalist model capable of effectively handling multiple VRP variants within $\mathcal{T}$.

\paragraph{Model Merging.}
Let $\theta \in \mathbb{R}^d$ denote the model parameters.
We consider a set of models $\mathcal{E} = \{\theta_0, \theta_1, \dots, \theta_M\}$, where expert model $\theta_m$, $\forall m \in \{1, \dots, M\}$, is obtained by fine-tuning a pre-trained model $\theta_0$ on task $T_m \in \mathcal{T}$.
All models share the same architecture but are specialized for different tasks, resulting in distinct task-specific capabilities.
Model merging aims to synthesize a new model $\theta_{\mathrm{merged}} \in \mathbb{R}^d$ by combining the parameters of expert models, typically using the pre-trained model as a shared reference point in parameter space $\theta_{\mathrm{merged}} = h(\theta_0, \theta_1, \dots, \theta_M)$, where $h$ denotes a parameter-level merging function that preserves the model architecture. Crucially, unlike parameter optimization via gradient descent, $h$ is typically designed as a direct algebraic computation (e.g., averaging).

\section{Methodology}
\subsection{Framework Overview}
\begin{figure*}[t]
  \begin{center}
    \centerline{\includegraphics[width=1\textwidth]{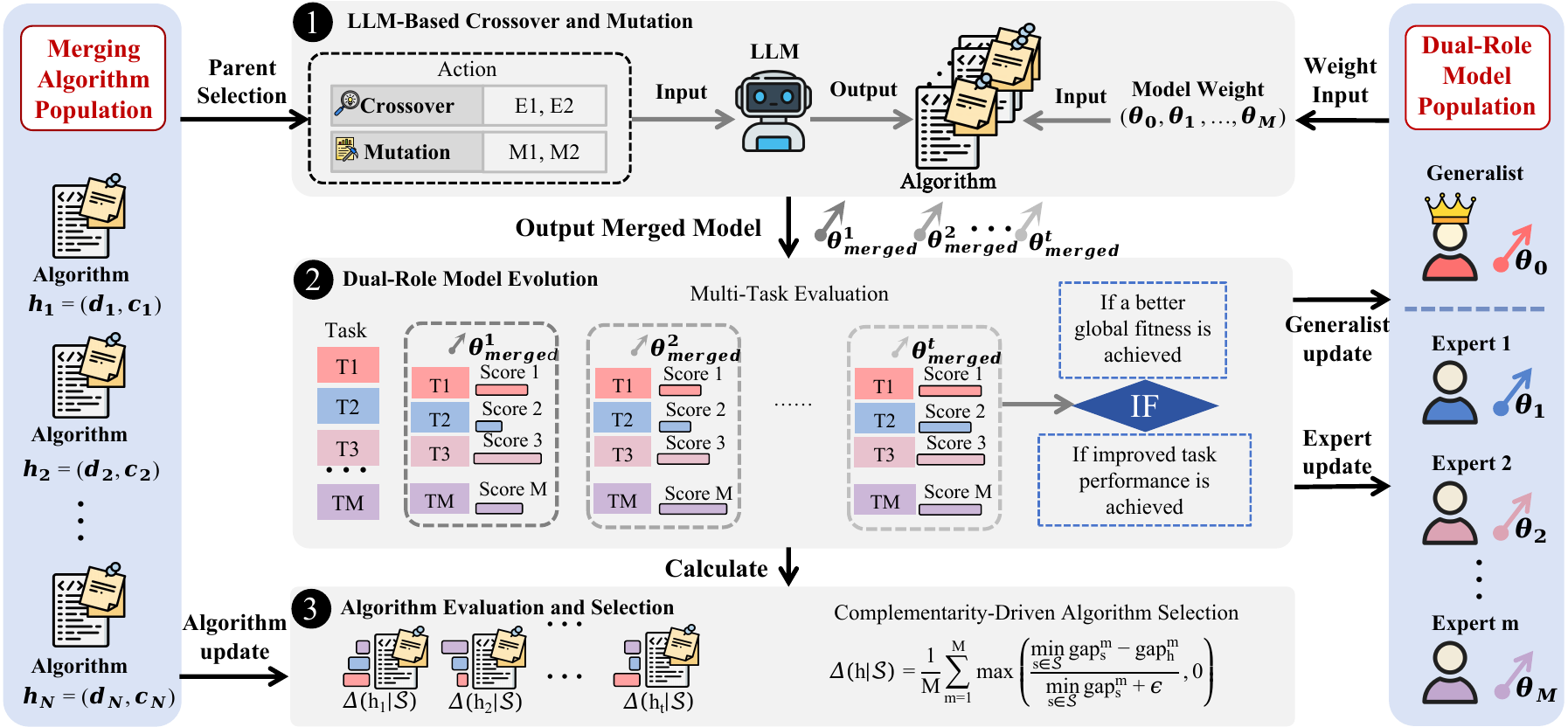}}
    \caption{
    Overview of the proposed CEMM, which establishes a closed-loop co-evolution between the algorithm population and the model population. \Circled{1} A large language model (LLM) serves as an evolutionary operator to evolve merging algorithms, which are applied to the current model population to generate merged models. \Circled{2} The merged models are evaluated across all tasks. A merged model replaces the generalist if it achieves better average performance, or updates the corresponding expert if it improves task-specific results. \Circled{3} Merging algorithms are assessed based on the performance of their generated models, and a new generation of algorithms is selected according to a complementarity-driven selection principle.
    }
    \label{fig_workflow}
  \end{center}
\end{figure*}

LLM-Empowered Co-Evolutionary Model Merging (CEMM) is a framework designed to co-evolve merging algorithms and source models, simultaneously addressing the two critical determinants of merging efficacy: \emph{how to merge} and \emph{what to merge}.
For algorithm evolution, CEMM leverages LLMs to generate merging algorithms, while introducing complementarity-driven selection mechanism based on their marginal task-wise contributions.
For model evolution, CEMM maintains a dual-role population that decouples the preservation of expert traits from generalist optimization, effectively mitigating model homogenization.
These two components establish a synergistic closed-loop co-evolution, facilitating the continuous integration of specialized capabilities into a strong generalist. The overall workflow of CEMM is illustrated in Figure~\ref{fig_workflow}.
\subsection{Merging Algorithm Evolution via LLMs}
\label{sec-4.2}
Designing optimal merging algorithms to effectively capture the complex interactions among expert models is a non-trivial challenge. To address this, we treat algorithm design as an optimization problem over executable code and leverage the synergy between evolutionary search and LLMs. While evolutionary search provides a gradient-free framework for exploration and exploitation, LLMs offer unique advantages in code generation and logical reasoning, making them ideal for navigating the vast space of algorithmic logic. By employing LLMs as evolutionary operators, CEMM iteratively generates and refines merging algorithms, enabling the automated discovery of adaptive, high-performance algorithms.

\noindent\textbf{Algorithm Representation and Initialization.}
Each individual in the algorithm population represents a complete model merging algorithm $h$, defined as a pair $(d, c)$.
Here, $d$ is a natural-language description that captures the core idea of the merging strategy, enabling conceptual reasoning and variation via LLMs, while $c$ is an executable program that implements the corresponding parameter-level transformation.
An initial population of $N$ individuals was generated by prompting an LLM with task instructions.

\noindent\textbf{LLM-Based Crossover and Mutation.}
To search the space of merging algorithms, CEMM generates $t$ new individuals in each iteration via LLM-based crossover and mutation operators as proposed in \citet{liu2024evolution}.
Each individual is generated from parent algorithms selected from the current population through one of four actions: two crossover actions (E1 and E2) or two mutation actions (M1 and M2).
The parent algorithms are sampled using a ranking-based roulette mechanism, with the selection probability $p(r)$ for an individual of rank $r$ defined as:
$p(r) = {\frac{1}{r + 1 + N}}/{\sum_{k=0}^{N-1} \frac{1}{k + 1 + N}},$
where $N$ denotes the population size and lower ranks correspond to the better performance.
These evolutionary principles provide flexible interfaces that empower LLMs to adaptively generate increasingly effective merging strategies beyond handcrafted designs. Prompt details are provided in Appendix~\ref{appendix:prompt}.

\noindent\textbf{Evaluation.}
Once new algorithms are generated, they must be evaluated to determine their quality before selection. Specifically, each algorithm $h$ is first executed on the current source model population $\mathcal{E}$ to synthesize a merged model $\theta_{\mathrm{merged}} = h(\mathcal{E})$. The resulting merged model is then evaluated on each task $T_m$, where performance is quantified by the optimality gap relative to traditional solvers.
The fitness of algorithm $i$ is defined as the average gap across tasks:
$\mathrm{fitness}_i = \frac{1}{M} \sum_{m=1}^M \mathrm{gap}_i^m$.
The quality of a merging algorithm is assessed based on the performance of the resulting merged model across tasks.

\noindent\textbf{Complementarity-Driven Algorithm Selection.}
To prevent convergence toward redundant strategies, we introduce a complementarity-driven algorithm selection mechanism at the algorithm population level. Unlike standard fitness-based selection, this approach explicitly favors algorithms that address the weaknesses of the current population. Specifically, we define the marginal contribution of a candidate algorithm $h$ relative to the selected set $\mathcal{S}$ as:
\begin{equation}
\label{select}
\Delta(h \mid \mathcal{S}) =
\frac{1}{M} \sum_{m=1}^M
\max \left(
\frac{\min_{s \in \mathcal{S}} \mathrm{gap}_s^m - \mathrm{gap}_h^m}
{\min_{s \in \mathcal{S}} \mathrm{gap}_s^m + \epsilon},
0
\right),
\end{equation}
where $\epsilon = 10^{-6}$ is a small constant for numerical stability.
The selection process is sequential.
The selected set $\mathcal{S}$ is initialized with the algorithm achieving the best fitness.
At each subsequent step, the candidate maximizing $\Delta(h \mid \mathcal{S})$ is iteratively added to $\mathcal{S}$.
When no candidate yields a positive improvement, selection reverts to fitness, and remaining algorithms are added in ascending order of fitness.
This process repeats until the desired survivor set size is reached.
This selection mechanism, coupled with algorithm generation via LLM-based crossover and mutation, establishes a continuous loop that yields diverse, high-quality merging algorithms and their corresponding merged models.

\noindent\textbf{Co-Evolution with Source Models.}
Compared with evolving merging algorithms in isolation, co-evolving them with a source model population enables algorithm optimization to be grounded in the evolving characteristics of the models being merged. As source models improve and become more specialized, they provide increasingly informative and higher-quality building blocks for merging. This prevents merging algorithms from overfitting to early-stage model parameters and leads to strategies that generalize better across different expert configurations than those evolved on a fixed model set.

\subsection{Source Model Evolution with Dual-Role Population}
CEMM maintains a dual-role population comprising a task-aligned expert pool and a global generalist. The expert pool strictly preserves the elite model for each individual task, while the global generalist tracks the best overall fitness (i.e., the smallest average gap) across all tasks. This structure explicitly safeguards specialized knowledge discovered during evolution, thereby fostering population differentiation.

\noindent\textbf{Initialization.}
CEMM starts from a pretrained NCO model, which serves as the initial global generalist. Task-aligned expert models are obtained by fine-tuning the pretrained model on individual VRP variants. Together, the generalist and experts form the dual-role model population.

\noindent\textbf{Dual-Role Model Evolution.}
Given a candidate merging algorithm, a new model is synthesized from the current population and evaluated across all tasks. Subsequently, the model population is updated based on the following criteria:

\begin{itemize}
    \item Expert Update: If the merged model outperforms the current expert on task $T_m$, $\forall m \in \{1, \dots, M\}$, it replaces $\theta_m$ in the task-aligned expert pool.
    \item Generalist Update: If the merged model achieves superior average performance across all tasks, it replaces the global generalist.
\end{itemize}
This mechanism ensures the generalist acts as an evolving substrate, continuously assimilating specialized traits from the expert pool while strictly preserving distinct expert capabilities, thereby achieving a robust synergy between task-specific performance and global generalization.

\noindent\textbf{Co-Evolution with Merging Algorithms.}
Compared with evolving the model population alone, co-evolution with merging algorithms provides a continuously improving repertoire of merging strategies tailored to the current models. This dynamic adaptation allows the population to overcome performance plateaus caused by rigid algorithms, ensuring that the integration of expert capabilities into the generalist remains effective as the population evolves.

\subsection{Inference}
During inference, CEMM supports two modes. The first, generalist inference, employs the global generalist to solve all tasks, prioritizing deployment efficiency. The second, ensemble inference, aligns with the SOTA merging method Genome~\cite{genome}, where candidate solutions are generated by a model set and the best is selected. Specifically, we employ the complementarity criterion, i.e., Equation~\ref{select}, to identify the top-$k$ models, consistent with the evolutionary process. This mode leverages the population's accumulated diversity, achieving significant performance gains with only a marginal increase in computational cost.

\begin{table*}[t]
\centering
  \renewcommand\arraystretch{1}  %微调行间距
    \resizebox{1\textwidth}{!}{
\begin{tabular}{ll|cccccc|ll|cccccc}
 \toprule
    \midrule
 & \multirow{2}{*}{Method} & \multicolumn{3}{c}{\( n=50 \)} & \multicolumn{3}{c|}{\( n=100 \)} &  & \multirow{2}{*}{Method} & \multicolumn{3}{c}{\( n=50 \)} & \multicolumn{3}{c}{\( n=100 \)} \\\cmidrule(lr){3-5} \cmidrule(lr){6-8} \cmidrule(lr){11-13} \cmidrule(lr){14-16}
 &  & Obj. & Gap & Time & Obj. & Gap & Time &  &  & Obj. & Gap & Time & Obj. & Gap & Time \\
    \midrule
 & PyVRP & 10.318 & * & 10.4m & 15.676 & * & 20.8m &  & PyVRP & 16.078 & * & 10.4m & 25.367 & * & 20.8m \\
  \cmidrule(lr){2-8}
 \cmidrule(lr){10-16}
 & Expert model & 10.439 & 1.174\% & 1s & 15.888 & 1.376\% & 7s &  & Expert model & 16.307 & 2.002\% & 1s & 26.139 & 3.028\% & 7s \\
 & RF-TE & 10.449 & 1.268\% & 1s & 15.899 & 1.449\% & 7s &  & RF-TE & 16.318 & 2.071\% & 1s & 26.165 & 3.128\% & 7s \\
  \cmidrule(lr){2-8}
 \cmidrule(lr){10-16}
 & Task Arithmetic & 10.448 & 1.259\% & 1s & 15.905 & 1.486\% & 7s &  & Task Arithmetic & 16.339 & 2.200\% & 1s & 26.200 & 3.260\% & 7s \\
 & Dare Ties & 10.444 & 1.221\% & 1s & 15.899 & 1.449\% & 7s &  & Dare Ties & 16.337 & 2.190\% & 1s & 26.201 & 3.270\% & 7s \\
 & PCB & 10.441 & 1.195\% & 1s & 15.908 & 1.506\% & 7s &  & PCB & 16.335 & 2.177\% & 1s & 26.212 & 3.311\% & 7s \\
 & Wudi & 10.863 & 5.328\% & 1s & 16.448 & 4.959\% & 8s &  & Wudi & 16.388 & 2.516\% & 1s & 26.320 & 3.734\% & 7s \\
 & Model Swarm & 10.448 & 1.267\% & 1s & 15.906 & 1.493\% & 7s &  & Model Swarm & 16.344 & 2.229\% & 1s & 26.211 & 3.303\% & 7s \\
 & Genome & 10.447 & 1.255\% & 1s & 15.899 & 1.448\% & 7s &  & Genome & 16.346 & 2.244\% & 1s & 26.213 & 3.312\% & 7s \\
  & CEMM & 10.440 & 1.184\% & 1s & 15.885 & 1.357\% & 7s &  & CEMM & 16.337 & 2.187\% & 1s & 26.189 & 3.217\% & 7s \\
 \cmidrule(lr){2-8}
 \cmidrule(lr){10-16}
 & Genome+ & 10.436 & 1.142\% & 3s & 15.865 & 1.229\% & 22s &  & Genome+ & 16.326 & 2.119\% & 4s & 26.134 & 3.004\% & 20s \\
\multirow{-12}{*}{\rotatebox{90}{CVRP}} & CEMM+ & \textbf{10.409} & \textbf{0.886\%} & 3s & \textbf{15.859} & \textbf{1.188\%} & 22s & \multirow{-12}{*}{\rotatebox{90}{VRPTW}} & CEMM+ & \textbf{16.261} & \textbf{1.716\%} & 4s & \textbf{26.060} & \textbf{2.715\%} & 20s \\
    \midrule
        \midrule
 & PyVRP & 6.510 & * & 10.4m & 9.738 & * & 20.8m &  & PyVRP & 10.518 & * & 10.4m & 15.806 & * & 20.8m \\
  \cmidrule(lr){2-8}
 \cmidrule(lr){10-16}
 & Expert model & 6.676 & 2.594\% & 1s & 10.111 & 3.813\% & 6s &  & Expert model & 10.664 & 1.381\% & 1s & 16.064 & 1.641\% & 6s \\
 & RF-TE & 6.681 & 2.669\% & 1s & 10.132 & 4.031\% & 6s &  & RF-TE & 10.679 & 1.517\% & 1s & 16.070 & 1.679\% & 6s \\
   \cmidrule(lr){2-8}
 \cmidrule(lr){10-16}
 & Task Arithmetic & 6.686 & 2.745\% & 1s & 10.132 & 4.036\% & 6s &  & Task Arithmetic & 10.669 & 1.424\% & 1s & 16.071 & 1.680\% & 6s \\
 & Dare Ties & 6.698 & 2.938\% & 1s & 10.125 & 3.963\% & 6s &  & Dare Ties & 10.664 & 1.382\% & 1s & 16.065 & 1.644\% & 6s \\
 & PCB & 6.692 & 2.839\% & 1s & 10.133 & 4.042\% & 6s &  & PCB & 10.669 & 1.429\% & 1s & 16.085 & 1.771\% & 6s \\
 & Wudi & 6.975 & 7.240\% & 1s & 10.480 & 7.613\% & 6s &  & Wudi & 11.027 & 4.880\% & 1s & 16.582 & 4.913\% & 6s \\
 & Model Swarm & 6.681 & 2.675\% & 1s & 10.141 & 4.121\% & 6s &  & Model Swarm & 10.672 & 1.456\% & 1s & 16.066 & 1.648\% & 6s \\
 & Genome & 6.677 & 2.609\% & 1s & 10.128 & 3.994\% & 6s &  & Genome & 10.666 & 1.397\% & 1s & 16.065 & 1.645\% & 6s \\
  & CEMM & 6.672 & 2.534\% & 1s & 10.120 & 3.904\% & 6s &  & CEMM & 10.668 & 1.414\% & 1s & 16.062 & 1.628\% & 6s \\
 \cmidrule(lr){2-8}
 \cmidrule(lr){10-16}
 & Genome+ & 6.664 & 2.411\% & 5s & 10.091 & 3.610\% & 19s &  & Genome+ & 10.654 & 1.282\% & 3s & 16.030 & 1.424\% & 19s \\
\multirow{-12}{*}{\rotatebox{90}{OVRP}} & CEMM+ & \textbf{6.653} & \textbf{2.243\%} & 5s & \textbf{10.085} & \textbf{3.551\%} & 19s & \multirow{-12}{*}{\rotatebox{90}{VRPL}} & CEMM+ & \textbf{10.633} & \textbf{1.086\%} & 3s & \textbf{16.026} & \textbf{1.395\%} & 19s \\
    \midrule
        \midrule
 & PyVRP & 9.677 & * & 10.4m & 14.393 & * & 20.8m &  & PyVRP & 10.620 & * & 10.4m & 16.196 & * & 20.8m \\
  \cmidrule(lr){2-8}
 \cmidrule(lr){10-16}
 & Expert model & 9.972 & 2.938\% & 1s & 14.944 & 3.853\% & 6s &  & Expert model & 10.812 & 2.018\% & 1s & 16.629 & 2.742\% & 6s \\
 & RF-TE & 9.980 & 3.013\% & 1s & 14.961 & 3.970\% & 6s &  & RF-TE & 10.821 & 2.108\% & 1s & 16.646 & 2.852\% & 6s \\
   \cmidrule(lr){2-8}
 \cmidrule(lr){10-16}
 & Task Arithmetic & 9.983 & 3.041\% & 1s & 14.974 & 4.063\% & 6s &  & Task Arithmetic & 10.825 & 2.134\% & 1s & 16.656 & 2.905\% & 6s \\
 & Dare Ties & 9.988 & 3.103\% & 1s & 14.971 & 4.039\% & 6s &  & Dare Ties & 10.826 & 2.167\% & 1s & 16.652 & 2.873\% & 6s \\
 & PCB & 9.974 & 2.957\% & 1s & 14.971 & 4.036\% & 6s &  & PCB & 10.822 & 2.119\% & 1s & 16.662 & 2.933\% & 6s \\
 & Wudi & 10.659 & 10.031\% & 1s & 15.530 & 7.904\% & 6s &  & Wudi & 11.182 & 5.999\% & 1s & 17.072 & 5.825\% & 7s \\
 & Model Swarm & 9.975 & 2.962\% & 1s & 14.953 & 3.918\% & 6s &  & Model Swarm & 10.824 & 2.118\% & 1s & 16.655 & 2.897\% & 6s \\
 & Genome & 9.976 & 2.974\% & 1s & 14.961 & 3.969\% & 6s &  & Genome & 10.822 & 2.096\% & 1s & 16.653 & 2.874\% & 6s \\
 & CEMM & 9.965 & 2.853\% & 1s & 14.959 & 3.962\% & 6s &  & CEMM & 10.816 & 2.034\% & 1s & 16.643 & 2.813\% & 6s \\
 \cmidrule(lr){2-8}
 \cmidrule(lr){10-16}
  & Genome+ & 9.958 & 2.789\% & 3s & 14.916 & 3.657\% & 19s &  & Genome+ & 10.808 & 1.949\% & 4s & 16.607 & 2.585\% & 20s \\
\multirow{-12}{*}{\rotatebox{90}{VRPB}} & CEMM+ & \textbf{9.937} & \textbf{2.572\%} & 3s & \textbf{14.894} & \textbf{3.503\%} & 19s & \multirow{-12}{*}{\rotatebox{90}{Average}} & CEMM+ & \textbf{10.779} & \textbf{1.701\%} & 4s & \textbf{16.585} & \textbf{2.471\%} & 20s\\
     \midrule
    \bottomrule
\end{tabular}}
\caption{Performance on 1,000 test instances across five VRP variants. The best-performing neural solvers are highlighted in \textbf{bold}. All neural methods adopt the RF-TE backbone.}
\label{table-main}
\end{table*}

\section{Experiments}
\label{sec:experiments}
We evaluate CEMM against multi-task learning paradigm and model-merging methods across five VRP variants.
All experiments are conducted on an NVIDIA RTX 3090 GPU and an AMD Ryzen 5 3600 CPU. We aim to answer the following research questions:
\textbf{Q1.} Compared with the multi-task learning paradigm and existing model merging methods, can CEMM achieve better performance across different NCO backbone models?
\textbf{Q2.} Does CEMM demonstrate strong generalization on benchmark instances of different scales?
\textbf{Q3.} Compared with existing iterative dynamic merging methods, does CEMM achieve higher efficiency?
\textbf{Q4.} Are the key evolutionary components of CEMM effective?

\noindent\textbf{Model Setting.}
Two representative multi-task VRP backbone models, RF-TE~\cite{routefinder} and POMO-MTL~\cite{pomomtl}, are employed. Task-specific expert models are derived by fine-tuning a pre-trained generalist (from public checkpoints) on each task (see Appendix~\ref{appendix:expert} for details).

\noindent\textbf{Problem Setting.}
The five representative VRP variants are considered: CVRP, OVRP, VRPB, VRPL, and VRPTW. We follow the data generation procedure and settings of RF-TE. Two problem scales are considered: For instances with $n=50$ and $n=100$ nodes, the validation set includes 1,000 and 128 instances, respectively. The test sets consist of 1,000 randomly generated instances as well as benchmark instances from CVRPLib~\cite{cvrplib}.

\noindent\textbf{Baselines.}
\textit{(1) Traditional Methods.} We adopt the state-of-the-art PyVRP~\cite{pyvrp}, solving each instance using a single CPU. Time limits are set to 10 seconds and 20 seconds for instances with $n=50$ and $n=100$, respectively.
\textit{(2) Multi-Task Learning Methods.} We adopt RF-TE and POMO-MTL, which serve as the backbones for all experiments. In this setting, each of them is fine-tuned on a mixed dataset covering all five tasks. POMO-MTL follows the same pre-training and fine-tuning protocols as RF-TE.
\textit{(3) Static Model Merging Methods.} Classic methods, including Task Arithmetic~\cite{task_arithmetic}, DARE-TIES~\cite{DARE}, PCB~\cite{PCB}, and Wudi~\cite{WUDI}, are considered. These methods perform model merging independently of the validation set.
\textit{(4) Dynamic Model Merging Methods.} We consider Model Swarm~\cite{Model_Swarms}, Genome~\cite{genome}, and its enhanced version with ensemble inference, Genome+. Note that both dynamic merging methods and CEMM require validation samples for evolutionary iterations.
All merging methods are implemented using identical backbone models to ensure fair comparison.

\noindent\textbf{Evolution Setting.}
CEMM employs GPT-4o as the LLM model to generate merging algorithms. For all dynamic methods and CEMM, the population size is set to $N=5$, and $t=20$ new algorithms are generated per iteration for a maximum of 30 iterations, resulting in up to 600 model merging steps.
At the start of optimization, we input the above static methods as seeds to guide heuristic design.

\noindent\textbf{Inference \& Metrics.}
For all neural models, we adopt greedy rollout with $\times$8 instance augmentation~\cite{routefinder}.
Aligning with Genome+, CEMM+ employs ensemble inference with $k=3$.
We report the average results on the test sets, including the objective value (total cost), the optimality gap with respect to the best solutions obtained by PyVRP, and the total testing time.

\begin{figure}[ht]
\centering
  \includegraphics[width=0.9\linewidth]{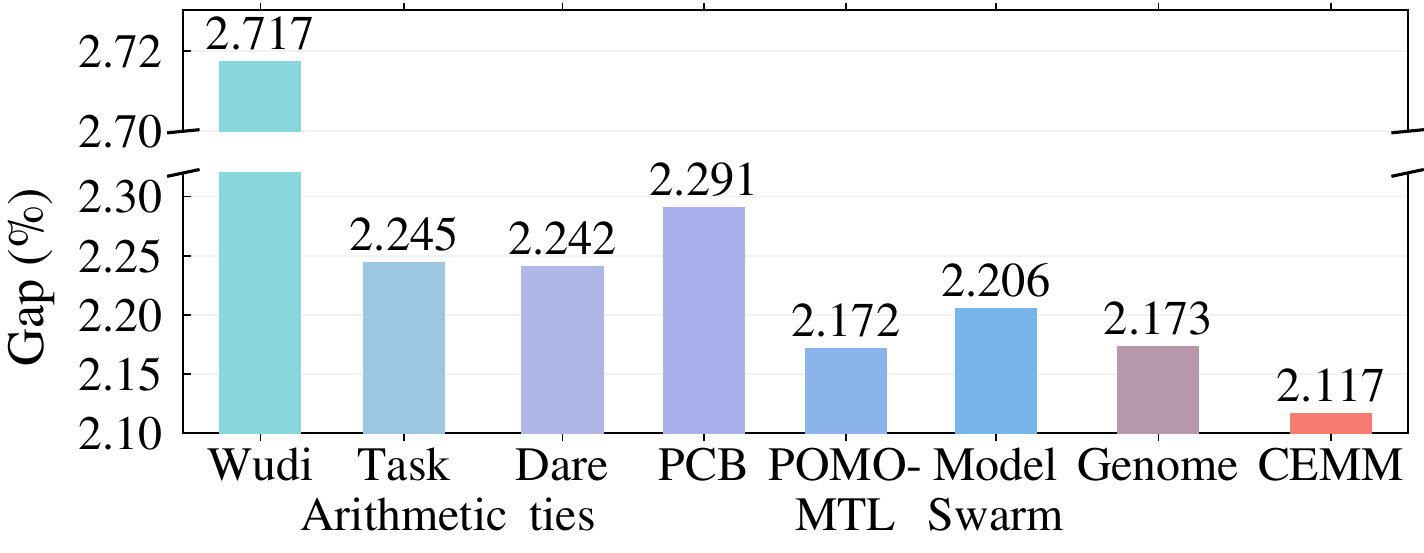}
  \caption{Average optimality gap across all tasks. All methods adopt the POMO-MTL backbone.}
  \label{fig-backbone}
\end{figure}

\subsection{Main Results (To Q1)}
Table~\ref{table-main} reports the results of all methods using the RF-TE backbone. Among single-model generalists, CEMM achieves the lowest average gap at both problem scales.
Furthermore, it even surpasses the corresponding experts on OVRP and VRPB at $n=50$, and on CVRP at $n=100$.
In contrast, Genome, the SOTA model merging method, yields a higher average gap than RF-TE at n=100 and fails to surpass any corresponding expert, supporting our motivation that existing merging methods do not transfer trivially to NCO.
When employing ensemble inference like Genome+, CEMM+ further improves the performance and consistently outperforms Genome+.
Statistical stability analyses are provided in Appendix~\ref{appendix:stability}.
Unlike Model Swarm and Genome, which rely on fixed handcrafted operators, CEMM co-evolves merging strategies and source models to better integrate capabilities of NCO expert models.

Furthermore, Figure~\ref{fig-backbone} presents the average results of all methods across all tasks on the POMO-MTL backbone. CEMM consistently achieves the best performance, demonstrating its robustness across different NCO backbones. Additional results with different LLMs are reported in Appendix~\ref{appendix:stability}.

\begin{table}[t]
\centering
\renewcommand{\arraystretch}{0.9}
\begin{adjustbox}{max width=\columnwidth}
  \resizebox{\linewidth}{!}{
  \begin{tabular}{cccccl}
    \toprule
    \midrule
    Method & A & E & P & X & Average \\
    \midrule
    RF-TE & 3.03\% & 3.89\% & 4.98\% & 5.12\% & 4.25\% \\
    \midrule
    Task Arithmetic & 2.94\% & 3.84\% & 5.62\% & 5.40\% & 4.45\% \\
    Dare Ties & 3.09\% & 3.93\% & 4.79\% & 5.40\% & 4.30\% \\
    PCB & 3.05\% & 4.05\% & 4.83\% & 4.95\% & 4.22\% \\
    Wudi & 3.54\% & 5.22\% & 6.59\% & 11.57\% & 6.73\% \\
    Model Swarm & 2.93\% & 3.80\% & 5.39\% & 5.29\% & 4.35\% \\
    Genome & 2.97\% & 3.97\% & 5.88\% & 5.27\% & 4.52\% \\
    CEMM & 2.86\% & 3.62\% & 4.59\% & 5.25\% & 4.08\% \\
    \midrule
    Genome+ & 2.63\% & 3.41\% & 4.87\% & 4.82\% & 3.93\% \\
    CEMM+ & \textbf{2.57\%} & \textbf{2.77\%} & \textbf{4.11\%} & \textbf{4.68\%} & \textbf{3.53\%} \\
    \midrule
    \bottomrule
  \end{tabular}}
\end{adjustbox}
  \captionof{table}{Results on CVRPLib datasets.}
  \label{tab-cvrplib}
\end{table}

\subsection{Benchmark Generalization (To Q2)}
To evaluate benchmark generalization, we test CEMM on four test suites from CVRPLib benchmark dataset, comprising 94 instances from sets A, E, P, and X, with graph sizes ranging from 32 to 247 and diverse node distributions and demands.
All merging methods are derived from models trained on $n=100$ using the RF-TE backbone. The results are summarized in Table~\ref{tab-cvrplib}. CEMM achieves the best average performance, which is further amplified under the CEMM+ setting. This demonstrates that the merged models obtained via CEMM generalize better to benchmark instances.

\subsection{CEMM's Efficiency (To Q3)}
\begin{figure}[ht]
\centering
\includegraphics[width=0.85\linewidth]{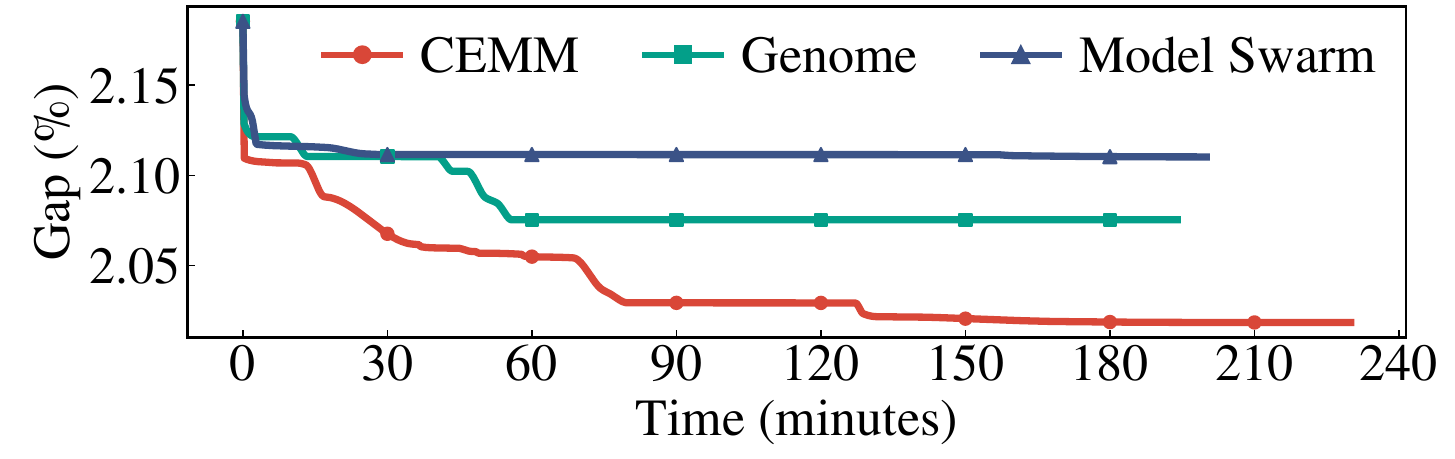}
  \caption{
    Evolutionary curves of CEMM and dynamic merging baselines on RF-TE with $n=50$.
  }
  \label{fig-Efficiency}
\end{figure}

Because LLM-based algorithm generation introduces additional overhead, we compare all dynamic merging methods under the same \emph{end-to-end} evolutionary time budget, including LLM prompting, response latency, model merging, evaluation, and selection.
As shown in Figure~\ref{fig-Efficiency}, all methods converge to stable performance within the given budget. Although CEMM slightly increases the iteration time, it still exhibits superior convergence under an equal time budget.
We attribute this advantage to two complementary mechanisms:
(1) The dual-role population preserves task-specific expertise during evolution, providing diverse and high-quality source models for merging.
(2) LLMs generate merging algorithms adapted to the evolving source models, while complementarity-driven selection retains algorithms that add marginal task-wise coverage.
Together, these mechanisms help CEMM exploit the current source models more effectively under the same time budget.

\subsection{Ablation Study (To Q4)}
We evaluate three ablations using the RF-TE backbone at $n=50$.
(1) \textit{CEMM w/o Co-Evo} replaces the LLM-generated merging programs with Genome's handcrafted crossover and mutation operators while retaining dual-role model evolution.
(2) \textit{CEMM w/o Dual-Role} replaces the separate expert and generalist updates with a single-role model population selected by average performance.
(3) \textit{CEMM w/o CDS} retains the other CEMM components but replaces complementarity-driven algorithm selection with fitness-based selection, retaining the algorithms with the lowest average gaps across tasks.

As shown in Table~\ref{tab:ablation}, removing any component degrades the average performance.
Without the co-evolution mechanism (w/o Co-Evo), the average gap increases from 2.034\% to 2.100\%, demonstrating the benefit of adaptive algorithm evolution. The w/o Dual-Role variant increases the gap to 2.081\%, supporting the importance of preserving task-specific expertise during evolution. Fitness-only selection (w/o CDS) also increases the average gap to 2.089\% and performs worse than CEMM on four of the five tasks, despite a slight improvement on VRPL. This result suggests that selection based solely on average fitness may favor gains concentrated on particular tasks, whereas complementarity-driven selection retains algorithms with distinct task-wise strengths and yields better overall performance. Together, these results demonstrate the complementary roles of adaptive algorithm evolution, task-complementary selection, and dual-role model evolution.

\begin{table}[t]
\centering
\renewcommand{\arraystretch}{1}
\begin{adjustbox}{max width=\columnwidth}
\resizebox{\linewidth}{!}{
  \begin{tabular}{ccccc}
    \toprule
    \midrule
    Method & w/o Dual-Role & w/o Co-Evo & w/o CDS & CEMM \\
    \midrule
    CVRP & 1.223\% & 1.283\% & 1.231\% & \textbf{1.184\%} \\
    OVRP & 2.592\% & 2.555\% & 2.623\% & \textbf{2.534\%} \\
    VRPB & 2.975\% & 2.921\% & 3.013\% & \textbf{2.853\%} \\
    VRPL & 1.418\% & 1.465\% & \textbf{1.381\%} & 1.414\% \\
    VRPTW & 2.195\% & 2.275\% & 2.198\% & \textbf{2.187\%} \\
    Average & 2.081\% & 2.100\% & 2.089\% & \textbf{2.034\%} \\
    \midrule
    \bottomrule
  \end{tabular}}
\end{adjustbox}
\caption{Ablation study.}
\label{tab:ablation}
\end{table}

\subsection{Additional Analysis}
Detailed settings and results are provided in Appendix~\ref{appendix:additional_analysis}.
\noindent\textbf{1. Probing Analysis.} CEMM preserves VRP-specific route-structure knowledge at the level of task experts and clearly outperforms Genome.
\noindent\textbf{2. Cross-Architecture Transfer.}
A merging program discovered on the RF-TE backbone transfers directly to POMO-MTL backbone and outperforms compared static merging methods, suggesting that the discovered merging strategy has the potential to generalize across NCO backbones.
\noindent\textbf{3. Cross-Scale OOD Generalization.}
CEMM also maintains consistent advantages on larger $n=200$ instances.
\noindent\textbf{4. Matched Inference Budget.}
Each expert is evaluated with a tripled inference budget to match that of CEMM+. CEMM+ outperforms experts on all tasks, indicating that its gains are not merely due to evaluating more rollouts.

\section{Conclusions}
\label{sec:Conclusion}
This paper presents LLM-Empowered Co-Evolutionary Model Merging (CEMM) to synthesize a robust generalist. CEMM combines LLM-generated merging programs with complementarity-driven algorithm selection in response to evolving source models. Meanwhile, the proposed dual-role population strategy simultaneously maintains task-specific specialization and generalist proficiency.
Extensive experiments across five representative VRP variants and two NCO backbones demonstrate that CEMM outperforms the multi-task learning paradigm and SOTA model-merging methods, while also surpassing task-specific experts in several settings. When combined with ensemble inference, its performance can be further enhanced.
A current limitation is that the evolutionary process relies on LLMs for algorithm generation, which incurs additional offline computational overhead. Future work will investigate more efficient evolution methods.

\section*{Acknowledgments}
This work is supported by the National Natural Science Foundation of China (62472461), and the Guangdong Basic and Applied Basic Research Foundation (2025A1515010129).

\bibliography{aaai2027}

% The appendix starts on a new page after the shared references.

\onecolumn
\appendix
\setcounter{secnumdepth}{2}
% Local heading styles for the one-column appendix.
\begingroup
\makeatletter
\renewcommand{\section}{%
  \@startsection{section}{1}{\z@}{-13pt}{7pt}%
  {\Large\bfseries\raggedright}}
\renewcommand{\subsection}{%
  \@startsection{subsection}{2}{\z@}{-10pt}{5pt}%
  {\large\bfseries\raggedright}}
\makeatother

\raggedbottom
\setlength{\intextsep}{9pt plus 1pt minus 1pt}
\setlength{\textfloatsep}{10pt plus 2pt minus 1pt}
\begingroup\small\setlength{\intextsep}{4pt}
\captionsetup{skip=4pt}
\setlength{\aboverulesep}{1.2pt}
\setlength{\belowrulesep}{1.6pt}
\par
\begingroup
\centering
\hrule height 3.5pt
\vspace{9pt}

\fontsize{18pt}{20pt}\selectfont\bfseries
Large Language Model-Empowered Co-Evolutionary\\
Model Merging for Neural Vehicle Routing Solvers (Appendix)\par

\vspace{9pt}
\hrule height 0.9pt
\endgroup

\section{Implementation Details}
\label{appendix:expert}
For the RF-TE backbone, we initialize all five experts from the same RouteFinder~\cite{routefinder} checkpoint at epoch 270 and fine-tune each expert on its respective task for 30 additional epochs. Each epoch consists of 100K VRP instances. We utilized the Adam optimizer with a learning rate of $3 \times 10^{-5}$ and set the batch sizes to 256 and 128 for $n = 50$ and $n = 100$, respectively. The learning rate was decayed by a factor of 0.1 during the final 5 epochs.
In Figure~\ref{fig_radar}, we visualize the performance (ranking) of the five initial expert models based on the RF-TE backbone across all datasets. It is evident that each model exhibits unique strengths, demonstrating that we have successfully obtained a diverse set of experts.
\begin{figure}[H]
    \centering
    \includegraphics[width=1\textwidth]{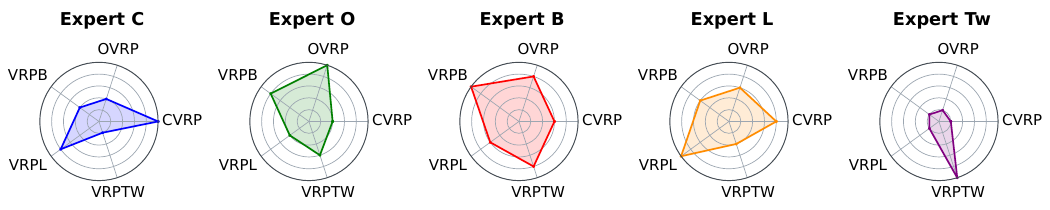}
    \caption{
    Capability distribution of expert models across five dimensions, highlighting their specialized strengths.
    }
    \label{fig_radar}
\end{figure}

\section{Stability Analysis}
\label{appendix:stability}
\subsection{Robustness to Different LLMs}
\label{appendix:Robustness_LLMs}
To evaluate the robustness to the choice of LLMs, we additionally conducted comparison experiments at (n=50) using two other LLMs, Gemini-3.1-flash-lite-preview and DeepSeek-V3.2. As shown in Table~\ref{tab:llm-performance}, GPT-4o achieves overall performance slightly better than Gemini, while being marginally inferior to DeepSeek; however, all three CEMM variants achieve a lower average optimality gap than the SOTA baseline, Genome. These results suggest that, although the quality of generated algorithms may vary with the capability of the underlying LLM, the core effectiveness of CEMM remains stable across different LLMs.
\begin{table}[H]
\caption{Performance comparison of CEMM with different LLMs.}
\label{tab:llm-performance}
\centering
\small
\begin{tabular*}{\linewidth}{@{\extracolsep{\fill}}lcccccc@{}}
\toprule
Method & CVRP & OVRP & VRPB & VRPL & VRPTW & Average \\
\midrule
Genome & 1.255\% & 2.609\% & 2.974\% & 1.397\% & 2.244\% & 2.096\% \\
Gemini-3.1-flash-lite-preview & 1.226\% & 2.561\% & 2.861\% & 1.404\% & 2.157\% & 2.042\% \\
GPT-4o & 1.184\% & 2.534\% & 2.853\% & 1.414\% & 2.187\% & 2.034\% \\
DeepSeek-V3.2 & 1.251\% & 2.416\% & 2.823\% & 1.474\% & 2.190\% & 2.031\% \\
\bottomrule
\end{tabular*}
\end{table}

\subsection{Statistical Stability}
\label{appendix:Statistical}
We conducted three independent runs on the RF-TE backbone model for all dynamic merging methods, multi-task baselines, and our proposed CEMM with $n=50$ to verify the stability of our approach. Table~\ref{table:standard_deviation} reports the mean and standard deviation of the optimality gap. Figure~\ref{confidence_intervals} shows 95\% confidence intervals for the mean gap, computed over the 1,000
test instances for each task. The intervals for CEMM+ and Genome+ overlap slightly on OVRP and do not overlap on the other four tasks. Overall, CEMM+ achieves the lowest mean gap on all five tasks, reducing the  five-task average gap from 1.977\% for Genome+ to 1.710\%.

\begin{table}[H]
\caption{Average optimality gap (\%) with standard deviation over three independent runs on 1,000 test instances ($n = 50$).}
\label{table:standard_deviation}
\centering
\small\setlength{\tabcolsep}{4pt}
\begin{tabular*}{\linewidth}{@{\extracolsep{\fill}}lcccccc@{}}
\toprule
Method & CVRP & OVRP & VRPB & VRPL & VRPTW & Average \\
\midrule
MTL & 1.264 $\pm$ 0.006 & 2.664 $\pm$ 0.017 & 3.028 $\pm$ 0.018 & 1.499 $\pm$ 0.024 & 2.060 $\pm$ 0.017 & 2.103 $\pm$ 0.008 \\
\midrule
Model Swarm & 1.221 $\pm$ 0.039 & 2.710 $\pm$ 0.036 & 2.944 $\pm$ 0.026 & 1.419 $\pm$ 0.032 & 2.331 $\pm$ 0.106 & 2.125 $\pm$ 0.025 \\
Genome & 1.221 $\pm$ 0.044 & 2.561 $\pm$ 0.124 & 3.044 $\pm$ 0.066 & 1.416 $\pm$ 0.023 & 2.261 $\pm$ 0.042 & 2.101 $\pm$ 0.031 \\
CEMM & 1.185 $\pm$ 0.005 & 2.549 $\pm$ 0.019 & 2.878 $\pm$ 0.043 & 1.420 $\pm$ 0.008 & 2.186 $\pm$ 0.003 & 2.044 $\pm$ 0.010 \\
\midrule
Genome+ & 1.134 $\pm$ 0.024 & 2.392 $\pm$ 0.138 & 2.892 $\pm$ 0.092 & 1.307 $\pm$ 0.033 & 2.161 $\pm$ 0.075 & 1.977 $\pm$ 0.037 \\
CEMM+ & \textbf{0.899 $\pm$ 0.034} & \textbf{2.253 $\pm$ 0.043} & \textbf{2.559 $\pm$ 0.011} & \textbf{1.100 $\pm$ 0.023} & \textbf{1.740 $\pm$ 0.025} & \textbf{1.710 $\pm$ 0.013} \\
\bottomrule
\end{tabular*}
\end{table}

\begin{figure}[H]
    \centering
    \captionsetup{skip=9pt}
    \includegraphics[width=\textwidth]{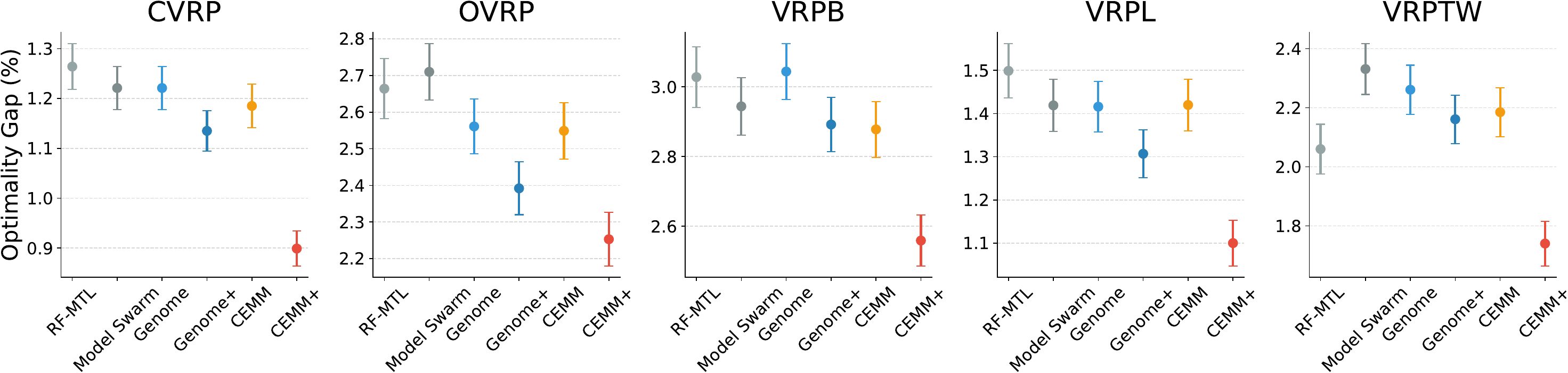}
    \caption{
   Performance ranges (95\% confidence intervals) across different methods on n = 50.
    }
    \label{confidence_intervals}
\end{figure}

\endgroup
\section{Prompts of CEMM}
\label{appendix:prompt}
Our prompt framework for LLM-generated merge algorithms can be categorized into Exploration (E1, E2) and Exploitation (M1, M2). Each strategy is structured around four components: Task Description, Strategy Instructions, Reference Algorithm, and Template Program. Below, we detail their underlying principles and present the specific prompts.

\newtcolorbox{dialogbox}[1][]{
    colback=white,
    colframe=blue!32!black, colbacktitle=blue!32!black, fonttitle=\bfseries,
    arc=3pt,
    boxrule=0.8pt,
    left=6pt,
    right=6pt,
    top=6pt,
    bottom=6pt,
    fontupper=\small, before skip=5pt, after skip=6pt,
    breakable,
    enhanced,
    #1
}
\lstdefinestyle{mystyle}{
    language=Python,
    basicstyle=\ttfamily\fontsize{8.1}{8.7}\selectfont,
    commentstyle=\color{black!76},
    keywordstyle=\color{blue!50!black}\bfseries,
    showstringspaces=false,
    keepspaces=true,
    columns=fullflexible, numbers=none, xleftmargin=4pt, xrightmargin=4pt,
    breaklines=true,
    frame=single, rulecolor=\color{black!45}, aboveskip=6pt, belowskip=7pt, captionpos=t
}
\definecolor{MyGreen}{rgb}{0,0.35,0.18}
\definecolor{MyBrown}{rgb}{0.45,0.22,0}
\definecolor{TemplateBlue}{rgb}{0.0,0.32,0.50}

\subsection{E1: Population-Level Innovation}
    This strategy drives global exploration by prompting the LLM to generate entirely novel merging paradigms. By reviewing the entire current population, the LLM is instructed to propose algorithms that are orthogonal to existing solutions, thereby expanding the search boundary into untouched algorithmic spaces.

\begin{dialogbox}[title=Prompt for E1,before upper={\setlength{\parskip}{2.5pt}}]
    \textcolor{MyBrown}{Your task is to design a new algorithm for merging the weights of multiple fine-tuned models into a single merged model that integrates knowledge from all models to improve performance.
The function must have exactly \textbf{two inputs}:
\begin{itemize}
    \item \texttt{base}: A dictionary representing the pre-trained model's \texttt{state\_dict}, where keys are parameter names and values are parameter tensors.
    \item \texttt{model\_dicts}: A list of dictionaries, where each dictionary is a fine-tuned model's \texttt{state\_dict} derived from the same \texttt{base} model. All models in this list must be merged.
\end{itemize}
Each fine-tuned model shares the same parameter structure as \texttt{base}.
The function should return \textbf{one output}:
\begin{itemize}
    \item \texttt{merged}: The merged model's \texttt{state\_dict}.
\end{itemize}}

Below are all N algorithms currently in the population. The first algorithm includes both its description and code implementation, while the others only include their algorithm descriptions:

    No.1 algorithm and the corresponding code:

    \textcolor{MyGreen}{\{algorithm description\}}

    \textcolor{MyGreen}{\{Code\}}

    No.2 algorithm description:

    \textcolor{MyGreen}{\{algorithm description\}}

    ...

    No.N algorithm description:

    \textcolor{MyGreen}{\{algorithm description\}}

    Now, propose a completely new merging algorithm that is fundamentally different from all of the above algorithms in both concept and implementation. The new algorithm should explore a different merging strategy that has not been used by any algorithm in the current population.

    Firstly, describe your new algorithm and main steps in one sentence. Enclose the description in  \texttt{curly braces}.

    Secondly, implement the following Python function, ensuring code robustness by validating tensor broadcasting, avoiding direct indexing on potentially empty tensors, and ensuring numerical stability:

    \textcolor{TemplateBlue}{\{Template Projection\}}

    Do not give additional explanations.
    \end{dialogbox}

\clearpage
\subsection{E2: Algorithmic Crossover}
    Acting as an evolutionary crossover operator, this strategy synthesizes a new algorithm by integrating insights from two distinct parent algorithms. The LLM is tasked with inheriting conceptual strengths from the provided references while establishing a unique implementation form, promoting the recombination of effective merging heuristics.

\begin{dialogbox}[title=Prompt for E2]
    \textcolor{MyBrown}{Your task is to design a new algorithm for merging the weights of multiple fine-tuned models into a single merged model that integrates knowledge from all models to improve performance.
The function must have exactly \textbf{two inputs}:
\begin{itemize}
    \item \texttt{base}: A dictionary representing the pre-trained model's \texttt{state\_dict}, where keys are parameter names and values are parameter tensors.
    \item \texttt{model\_dicts}: A list of dictionaries, where each dictionary is a fine-tuned model's \texttt{state\_dict} derived from the same \texttt{base} model. All models in this list must be merged.
\end{itemize}
Each fine-tuned model shares the same parameter structure as \texttt{base}.
The function should return \textbf{one output}:
\begin{itemize}
    \item \texttt{merged}: The merged model's \texttt{state\_dict}.
\end{itemize}}

Below are 2 reference algorithms with their descriptions and code implementations:

    No.1 algorithm and the corresponding code:

    \textcolor{MyGreen}{\{algorithm description\}}

    \textcolor{MyGreen}{\{Code\}}

    No.2 algorithm description:

    \textcolor{MyGreen}{\{algorithm description\}}

    \textcolor{MyGreen}{\{Code\}}

    Now, propose a new merging algorithm that is conceptually inspired by the given ones but has a fundamentally different form in both idea and implementation.

    Firstly, describe your new algorithm and main steps in one sentence. Enclose the description in \texttt{curly braces}.

    Secondly, implement the following Python function, ensuring code robustness by validating tensor broadcasting, avoiding direct indexing on potentially empty tensors, and ensuring numerical stability:

    \textcolor{TemplateBlue}{\{Template Projection\}}

    Do not give additional explanations.
    \end{dialogbox}

\medskip
\subsection{M1: Structural Mutation}
    This strategy facilitates local exploitation by performing structural modifications on a single high-performing ancestor. It instructs the LLM to introduce functional variations or logical adjustments to the existing code structure, thereby refining the algorithm's mechanism without completely discarding its proven core logic.

\begin{dialogbox}[title=Prompt for M1]
    \textcolor{MyBrown}{Your task is to design a new algorithm for merging the weights of multiple fine-tuned models into a single merged model that integrates knowledge from all models to improve performance.
The function must have exactly \textbf{two inputs}:
\begin{itemize}
    \item \texttt{base}: A dictionary representing the pre-trained model's \texttt{state\_dict}, where keys are parameter names and values are parameter tensors.
    \item \texttt{model\_dicts}: A list of dictionaries, where each dictionary is a fine-tuned model's \texttt{state\_dict} derived from the same \texttt{base} model. All models in this list must be merged.
\end{itemize}
Each fine-tuned model shares the same parameter structure as \texttt{base}.
The function should return \textbf{one output}:
\begin{itemize}
    \item \texttt{merged}: The merged model's \texttt{state\_dict}.
\end{itemize}}

I have one algorithm with its description and code implementation:

    \textcolor{MyGreen}{\{algorithm description\}}

    \textcolor{MyGreen}{\{Code\}}

Please assist me in creating a new algorithm that has a different form but can be a modified version of the algorithm provided.

Firstly, describe your new algorithm and main steps in one sentence. The description must be inside a \texttt{curly braces}.

Secondly, implement the following Python function, ensuring code robustness by validating tensor broadcasting, avoiding direct indexing on potentially empty tensors, and ensuring numerical stability:

    \textcolor{TemplateBlue}{\{Template Projection\}}

    Do not give additional explanations.
    \end{dialogbox}

\clearpage
\subsection{M2: Hyperparameter Refinement}
    Focusing on fine-grained exploitation, this strategy directs the LLM to identify and recalibrate key control parameters (e.g., scaling factors, thresholds) within a given algorithm. It aims to generate a variant with optimized parameter settings that enhance the merging behavior for improved fitness, while preserving the original algorithmic structure.

\begin{dialogbox}[title=Prompt for M2]
    \textcolor{MyBrown}{Your task is to design a new algorithm for merging the weights of multiple fine-tuned models into a single merged model that integrates knowledge from all models to improve performance.
The function must have exactly \textbf{two inputs}:
\begin{itemize}
    \item \texttt{base}: A dictionary representing the pre-trained model's \texttt{state\_dict}, where keys are parameter names and values are parameter tensors.
    \item \texttt{model\_dicts}: A list of dictionaries, where each dictionary is a fine-tuned model's \texttt{state\_dict} derived from the same \texttt{base} model. All models in this list must be merged.
\end{itemize}
Each fine-tuned model shares the same parameter structure as \texttt{base}.
The function should return \textbf{one output}:
\begin{itemize}
    \item \texttt{merged}: The merged model's \texttt{state\_dict}.
\end{itemize}}

I have one algorithm with its description and code implementation:

    \textcolor{MyGreen}{\{algorithm description\}}

    \textcolor{MyGreen}{\{Code\}}

Please identify the main algorithm parameters and assist me in creating a new algorithm that has a different parameter settings of the score function provided.

Firstly, describe your new algorithm and main steps in one sentence. The description must be inside a \texttt{curly braces}.

Secondly, implement the following Python function, ensuring code robustness by validating tensor broadcasting, avoiding direct indexing on potentially empty tensors, and ensuring numerical stability:

    \textcolor{TemplateBlue}{\{Template Projection\}}

    Do not give additional explanations.
    \end{dialogbox}

\section{LLM-generated Merging Algorithms}
\label{Merging_Algorithms}
In this section, we present two examples of merging algorithms automatically generated during the LLM-driven evolutionary search of CEMM. These examples illustrate the diversity of merging strategies explored by our framework.
\renewcommand{\lstlistingname}{Merging Algorithm}
\lstset{style=mystyle}
\begin{lstlisting}[caption={Coordinate-wise median of parameter updates},label={alg:median}]
import torch
import copy

def merge_models(base, model_dicts):
    '''
    Args:
        base (dict): State dict of the pre-trained (base) model.
        model_dicts (list[dict]): List of fine-tuned model state dicts; all models in this list must be merged.
    Returns:
        merged (dict): State dict of the merged model.
    '''

    # ---- Initialization ----
    merged = copy.deepcopy(base)
    
    # ---- Model Merging Loop ----
    for key in base.keys():
        # Create a list of updates for this parameter from all models
        updates = [(model_dict[key] - base[key]) for model_dict in model_dicts]
        
        # Stack updates to form a tensor for median calculation
        updates_stacked = torch.stack(updates)
        
        # Calculate the median of the updates
        median_updates = torch.median(updates_stacked, dim=0).values
        
        # Update the merged model parameter using the median of updates
        merged[key] = base[key] + median_updates

    return merged
\end{lstlisting}

\clearpage
\subsection{Coordinate-Wise Median}
The first algorithm merges models by applying an element-wise median operator to parameter updates obtained from multiple fine-tuned models.
Given a pre-trained base model $ \theta_0 $ and a set of fine-tuned models
$
\{\theta_1, \dots, \theta_M\},
$
the algorithm first constructs task-specific update vectors
\begin{equation}
\Delta_i = \theta_i - \theta_0, \quad i = 1,\dots,M.
\end{equation}

For each parameter entry $ p $, the merged update is computed as:
\begin{equation}
\Delta^\star(p) = \mathrm{median}\left( \Delta_1(p), \Delta_2(p), \dots, \Delta_M(p) \right).
\end{equation}

The merged model is then obtained by:
\begin{equation}
\theta_{\mathrm{merged}} = \theta_0 + \Delta^\star.
\end{equation}

The median operator provides a robust estimate of the central tendency of task-specific updates. Unlike mean-based merging, it is less sensitive to extreme coordinate values and therefore suppresses large but inconsistent parameter shifts introduced by individual fine-tuning processes.

From an optimization perspective, the median minimizes the sum of absolute deviations:
\begin{equation}
\Delta^\star(p)\in
\arg\min_x \sum_{i=1}^M \left| \Delta_i(p) - x \right|.
\end{equation}

As a result, the merged update tends to retain coordinate-wise changes supported by multiple source models while suppressing extreme task-specific values.
This algorithm requires no additional training, introduces no auxiliary parameters, and operates purely at the parameter level. Its emergence illustrates that the evolutionary process can recover merging rules grounded in classical robust statistics without explicit human design.

\subsection{Learned Tensor-Specific Weights}
In contrast to the static statistical rule of the first method, the second merging strategy introduces a dynamic, learning-based mechanism.

This strategy introduces a small auxiliary neural network to adaptively determine the contribution of each fine-tuned model to the merged update. The auxiliary network is trained using only the parameter updates without accessing the original training data.

Let \(k\) index the parameter tensors in the model state dictionary, and let
\begin{equation}
\Delta_i^{(k)}
=
\theta_i^{(k)}-\theta_0^{(k)},
\qquad i=1,\ldots,M,
\end{equation}
denote the update of model \(i\) for parameter tensor \(k\). For each tensor, we compute the model-wise mean updates
\begin{equation}
s_i^{(k)}
=
\operatorname{mean}\!\left(\Delta_i^{(k)}\right),
\end{equation}
and form the input vector
\(\mathbf{s}^{(k)}=(s_1^{(k)},\ldots,s_M^{(k)})\).
The auxiliary network then produces a tensor-specific weight vector
\begin{equation}
\mathbf{w}^{(k)}
=
f_{\phi}\!\left(\mathbf{s}^{(k)}\right),
\qquad
\sum_{i=1}^{M}w_i^{(k)}=1,
\quad
w_i^{(k)}\geq 0,
\end{equation}
where \(f_{\phi}\) denotes the auxiliary neural network parameterized by \(\phi\), and the weight constraints are enforced by its softmax output layer.

The merged update for parameter tensor \(k\) is
\begin{equation}
\Delta_{\mathrm{merged}}^{(k)}
=
\sum_{i=1}^{M}
w_i^{(k)}\Delta_i^{(k)}.
\end{equation}
The auxiliary network is trained by minimizing
\begin{equation}
\mathcal{L}(\phi)
=
-\sum_{k}
\left\|
\sum_{i=1}^{M}
w_i^{(k)}(\phi)\Delta_i^{(k)}
\right\|_F.
\end{equation}

Thus, the shared network produces a potentially different set of model weights for each parameter tensor based on its mean updates. The objective encourages weighted updates with large norms, but does not explicitly enforce agreement among task updates.

Both examples illustrate the diversity of algorithmic behaviors---robust coordinate-wise aggregation and learned tensor-specific weighting---that can emerge in the LLM-driven evolutionary framework.

\clearpage
\begin{lstlisting}[caption={Learned tensor-specific weights},label={alg:weights}]
import torch
import torch.nn.functional as F

def merge_models(base, model_dicts):
    '''
    Args:
        base (dict): State dict of the pre-trained (base) model.
        model_dicts (list[dict]): List of fine-tuned model state dicts; all models in this list must be merged.
    Returns:
        merged (dict): State dict of the merged model.
    '''
    
    # Initialize the merged model's state_dict
    merged = {k: base[k].clone() for k in base.keys()}
    
    # Simple auxiliary model for learning weights
    class WeightNet(torch.nn.Module):
        def __init__(self, input_dim, hidden_dim, output_dim):
            super(WeightNet, self).__init__()
            self.fc1 = torch.nn.Linear(input_dim, hidden_dim)
            self.fc2 = torch.nn.Linear(hidden_dim, output_dim)

        def forward(self, x):
            x = F.relu(self.fc1(x))
            x = F.softmax(self.fc2(x), dim=-1)
            return x

    # Determine the number of models
    n_models = len(model_dicts)
    
    # Create an auxiliary neural network
    weight_net = WeightNet(n_models, 16, n_models)
    
    optimizer = torch.optim.Adam(weight_net.parameters(), lr=0.001)
    
    # Training the auxiliary network
    num_epochs = 100
    for epoch in range(num_epochs):
        total_loss = 0
        for k in base.keys():
            # Stack deltas for each parameter
            deltas = torch.stack([model_dict[k] - base[k] for model_dict in model_dicts])
            
            # Pass deltas through the weight network
            weights = weight_net(deltas.view(n_models, -1).mean(dim=1))
            
            # Compute weighted average of deltas
            weighted_delta = torch.sum(weights.view(-1, *([1] * (deltas.dim() - 1))) * deltas, dim=0)
            
            # Compute loss as the negative of average delta magnitude (to learn meaningful weights)
            loss = -torch.norm(weighted_delta)
            total_loss += loss
        
        # Backpropagation
        optimizer.zero_grad()
        total_loss.backward()
        optimizer.step()
    
    # Apply learned weights to merge models
    with torch.no_grad():
        for k in base.keys():
            deltas = torch.stack([model_dict[k] - base[k] for model_dict in model_dicts])
            weights = weight_net(deltas.view(n_models, -1).mean(dim=1))
            weighted_delta = torch.sum(weights.view(-1, *([1] * (deltas.dim() - 1))) * deltas, dim=0)
            merged[k] += weighted_delta

    return merged
\end{lstlisting}

\clearpage
\section{Additional Analysis}
\label{appendix:additional_analysis}
\subsection{Probing Analysis}
At \(n=50\), we conduct probing experiments on task-specific experts from the RF-TE backbone and their merged models produced by Genome and CEMM.
Following Probing Task~4 in~\cite{zhangprobing}, we train a probe on the final encoder embeddings to predict whether two customer nodes belong to the same optimal route. We construct 20,000 labeled positive and negative node pairs from $n=50$ instances and report AUC across the five VRP variants.

As shown in Table~\ref{tab:probing_analysis}, CEMM matches the task-specific experts in average AUC (\(0.907\)) and clearly outperforms Genome (\(0.752\)). Its AUC differs from that of the corresponding expert by at most \(0.003\) on every variant. These results suggest that CEMM retains VRP-specific route-structure knowledge after merging.

\begin{table}[H]
\centering
\caption{Route-structure probing AUC at $n=50$.}
\label{tab:probing_analysis}
\resizebox{0.7\textwidth}{!}{
\begin{tabular}{lcccccc}
\toprule
Method & CVRP & OVRP & VRPB & VRPL & VRPTW & Average \\
\midrule
Expert model & 0.918 & 0.924 & 0.881 & 0.909 & 0.901 & 0.907 \\
Genome       & 0.749 & 0.795 & 0.744 & 0.762 & 0.709 & 0.752 \\
CEMM         & 0.918 & 0.923 & 0.880 & 0.910 & 0.904 & 0.907 \\
\bottomrule
\end{tabular}}
\end{table}

\subsection{Cross-Backbone Transfer}
We directly apply merging algorithm~\ref{alg:median} from Appendix~\ref{Merging_Algorithms}, discovered on the RF-TE backbone, to the POMO-MTL backbone without further algorithm search.
As shown in Figure~\ref{fig:algorithm_generalization}, it achieves an average gap of 2.219\%, outperforming all compared static merging methods.
This result suggests that the merging strategy discovered by CEMM has the potential to transfer across NCO architectures for VRPs.

\begin{figure}[H]
\centering
\includegraphics[width=0.5\textwidth]{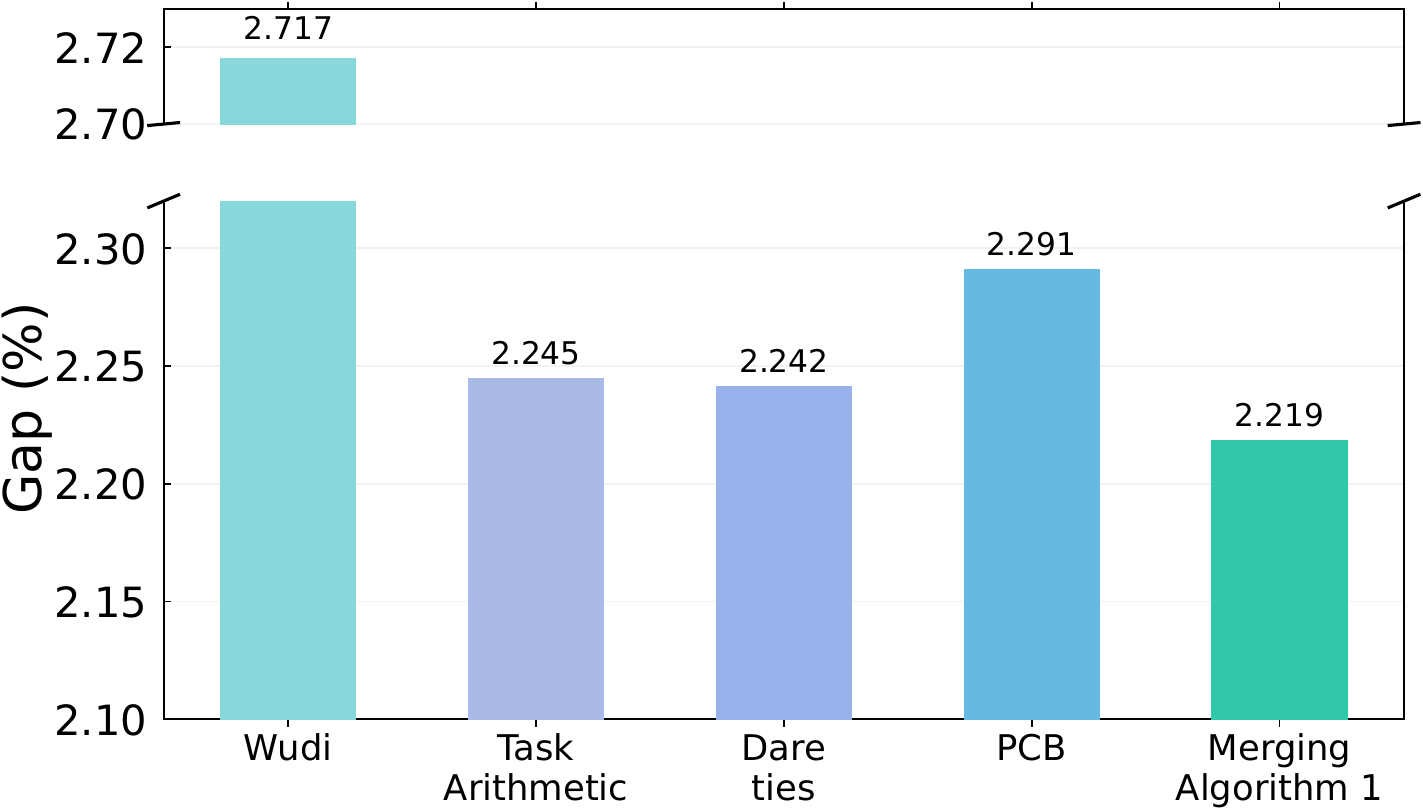}
\caption{Average optimality gap on POMO-MTL. Merging Algorithm~\ref{alg:median}, discovered on RF-TE source models, is applied unchanged to POMO-MTL source models.}
\label{fig:algorithm_generalization}
\end{figure}

\subsection{Cross-Scale Out-of-Distribution Generalization}

We evaluate the RF-TE backbone models obtained at $n=100$ on larger $n=200$ instances across the same five VRP variants.
As shown in Table~\ref{tab:n200}, CEMM consistently outperforms Genome across all five tasks, while CEMM+ consistently outperforms Genome+.
The average gaps decrease from 7.558\% to 7.228\% for single-model inference and from 6.833\% to 6.335\% for ensemble inference.
These results suggest that the models obtained through CEMM exhibit stronger cross-scale generalization potential.

\begin{table}[H]
\centering
\caption{Optimality gaps (\%) on $n=200$ instances using models obtained at $n=100$.}
\label{tab:n200}
\resizebox{0.6\textwidth}{!}{
\begin{tabular}{lcccccc}
\toprule
Method & CVRP & OVRP & VRPB & VRPL & VRPTW & Average \\
\midrule
Genome  & 5.065 & 10.361 & 11.095 & 5.799 & 5.471 & 7.558 \\
CEMM    & \textbf{4.839} & \textbf{9.780} & \textbf{10.805} & \textbf{5.380} & \textbf{5.335} & \textbf{7.228} \\
\midrule
Genome+ & 4.774 & 8.991 & 10.160 & 5.084 & 5.155 & 6.833 \\
CEMM+   & \textbf{4.406} & \textbf{8.420} & \textbf{9.301} & \textbf{4.772} & \textbf{4.775} & \textbf{6.335} \\
\bottomrule
\end{tabular}}
\end{table}

\clearpage
\subsection{Matched Inference Budget}
\label{appendix:compute_matched_inference}
In the default setting, each task-specific expert uses $\times8$ instance augmentation, whereas CEMM+ and Genome+ evaluate $k=3$ models with $\times8$ augmentation each, resulting in a threefold rollout budget. To match the rollout budget, we increase each task-specific expert from $\times8$ to $\times24$ augmentation via rotational invariance~\cite{kim2022sym}, matching the number of rollouts used by CEMM+. As shown in Table~\ref{tab:matched_budget}, CEMM+ outperforms the experts on all five tasks at $n=50$, reducing the average gap from $1.826\%$ to $1.701\%$. This indicates that its improvement is not solely attributable to the larger rollout budget.

\begin{table}[H]
\centering
\caption{Comparison under same rollout budgets at $n=50$ using the RF-TE backbone.}
\label{tab:matched_budget}
\resizebox{0.7\linewidth}{!}{
\begin{tabular}{lcccccc}
\toprule
Method & CVRP & OVRP & VRPB & VRPL & VRPTW & Average \\
\midrule
Expert ($\times 24$) & 1.034\% & 2.374\% & 2.731\% & 1.206\% & 1.785\% & 1.826\% \\
Genome+ & 1.142\%  & 2.411\% & 2.789\% & 1.282\% & 2.119\% & 1.949\% \\
CEMM+ & \textbf{0.886\%} & \textbf{2.243\%} & \textbf{2.572\%} & \textbf{1.086\%} & \textbf{1.716\%} & \textbf{1.701\%} \\
\bottomrule
\end{tabular}}
\end{table}

\section{Broader Impacts}
\label{appendix:Impacts}
This work may positively impact real-world routing applications, such as logistics, transportation, and manufacturing, by providing a robust generalist neural solver for multiple VRP variants and reducing the need to train and deploy separate task-specific models. However, the LLM-driven evolutionary process introduces additional computational overhead, which may increase financial costs and raise sustainability concerns due to associated carbon emissions. Future work will explore more efficient LLM-driven operators to mitigate these potential drawbacks.

\endgroup

\end{document}